\UseRawInputEncoding
\documentclass[letterpaper, 10 pt, conference]{ieeeconf}
\IEEEoverridecommandlockouts
\usepackage{graphicx}
\usepackage{booktabs}
\usepackage{cite}
\usepackage{hyperref}
\usepackage{upgreek}
\usepackage{float}
\usepackage{diagbox}
\makeatletter
\let\NAT@parse\undefined
\makeatother
\hypersetup{
colorlinks=true,
linkcolor=cyan,
filecolor=blue,
urlcolor=red,
citecolor=green,
}
\usepackage{subfigure}
\usepackage{epsfig}
\usepackage{amsmath}
\usepackage{accents}
\usepackage{algorithm}
\usepackage{algorithmic}
\usepackage{xcolor}
\usepackage{bm}
\usepackage{url}
\usepackage{mathrsfs}
\usepackage{multirow}
\usepackage{amsthm}
\usepackage{amsmath, amssymb, amscd, amsthm, amsfonts}
\usepackage{tabularx}

\title{\LARGE \bf
Learning Contact-Guided Blind Navigation for Humanoid Robots}
\author{Shaohang Xu, Shing Ming Wong, Chung Yui Yeung, Wai Nam Tung, Gabriel Lai, and Chin Pang Ho%
\thanks{All authors are with the Department of Data Science, City University of Hong Kong, Hong Kong SAR, China.}%
}

\begin{document}

\maketitle
\thispagestyle{empty}
\pagestyle{empty}

\begin{abstract}
Humanoid navigation typically relies on cameras, depth sensors or LiDARs  to avoid obstacles before physical interaction. These sensing modalities, however, may become unreliable in darkness, smoke, or environments containing transparent and reflective objects. This work studies \emph{contact-guided blind navigation}, where a humanoid robot must reach a local target without remote obstacle sensing and receives only two binary hand-contact signals as obstacle-specific observations. To this end, we propose a hierarchical teacher-student framework to train a navigation policy built upon a locomotion controller. During training, a contact-gated teacher observes obstacle geometry only after the corresponding obstacle has been touched, while a privileged critic accesses the complete obstacle map. The teacher policy is distilled into a recurrent contact-only student through action supervision and latent representation alignment, followed by student-only reinforcement learning.
Simulation experiments demonstrate an average navigation success rate of 92.5\% across three obstacle scenarios, with favorable overall performance in interaction safety and completion efficiency compared to baselines. Real-world experiments on a Unitree G1 humanoid robot further demonstrate contact-triggered obstacle avoidance and target recovery without exteroceptive obstacle measurements.
\end{abstract}
\section{Introduction}
\label{sec:introduction}

Humanoid robots are increasingly expected to operate in unstructured and safety-critical environments \cite{li2023autonomous,xue2026collision}.
Existing humanoid navigation systems commonly rely on exteroceptive sensors, such as RGB cameras, depth cameras, and LiDAR, to detect obstacles and construct geometric representations of the surrounding environment~\cite{kim2025armor}.
Although these sensors enable collision avoidance before physical interaction occurs, their measurements may become unreliable or unavailable under adverse conditions \cite{zhang2024resilient}.
For example, camera-based perception degrades under insufficient illumination, smoke, dust, glare, or lens occlusion, while depth and range sensors may produce incomplete or erroneous measurements on transparent, reflective, or specular surfaces~\cite{singh2026asternav}.
When remote perception fails, a navigation controller may continue moving toward an undetected obstacle, resulting in unsafe body collisions, loss of balance, or falls.

\begin{figure}[t]
    \centering
    \includegraphics[width=8cm]{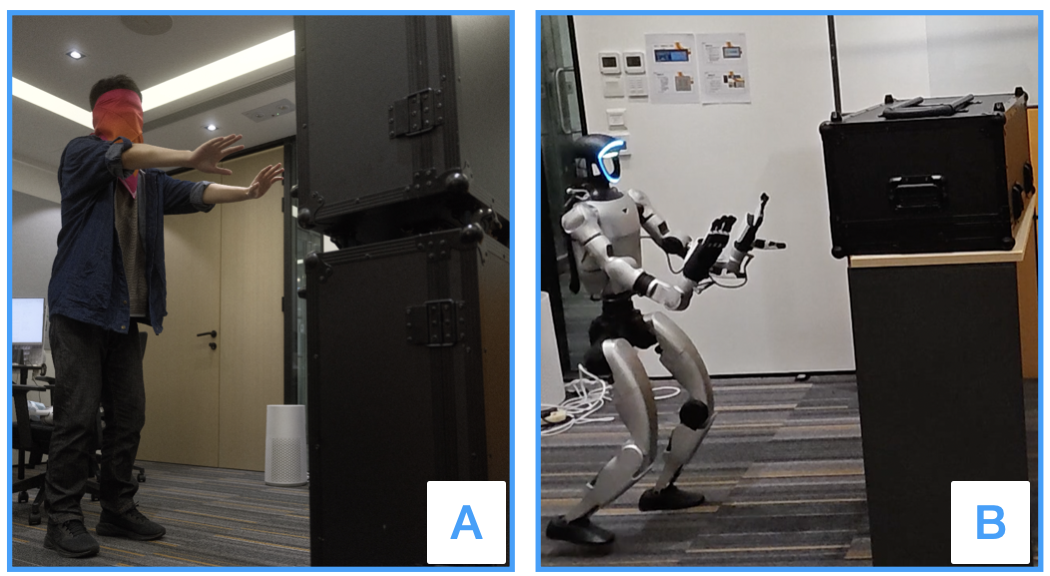}
    \caption{
       Human-inspired protective hand configuration for vision-denied navigation. (A) A blindfolded person places both hands in front of the torso, allowing the hands to detect an obstacle before potentially unsafe body contact occurs. (B) Inspired by this behavior, the humanoid adopts a nominal protective arm pose and uses hand contacts as tactile probes to detect obstacles, retain interaction information, and adjust its walking direction toward the target.
    }
    \label{fig:intro_fig}
\end{figure}

This work investigates the following question:
\emph{Can a humanoid robot perform goal-directed navigation and obstacle avoidance using physical hand contact as its source of obstacle-specific information?}
Humans exhibit a related behavior when moving through dark or visually obscured environments.
Instead of keeping their arms beside the torso, people often place their hands in front of the body as a protective configuration, as shown in Fig. \ref{fig:intro_fig}.
A hand contact reveals an obstacle before the head, torso, or lower limbs reach it, after which the person can retain the interaction information, adjust the walking direction, and continue toward the target.
This suggests that physical contact can serve not only as a collision event, but also as a sparse source of environmental information for navigation.

Inspired by this observation, we study \emph{contact-guided blind navigation} for humanoid robots.
Here, ``blind'' means that the deployed navigation policy uses no camera, depth sensor, LiDAR, terrain measurement, or obstacle map.
The robot holds both hands in front of the torso and receives only two binary signals indicating left- and right-hand contact.
The problem is inherently partially observable: contacts are sparse and short-lived; the absence of contact does not imply free space; and previously encountered obstacles may remain relevant even after the hands have disengaged.

Directly training a contact-only navigation policy is difficult because the policy must discover useful avoidance behaviors from sparse interaction signals. To this end, we propose a hierarchical teacher-student framework for contact-aware humanoid navigation.
A conventional privileged teacher with access to the complete obstacle map can substantially simplify training, but it introduces a fundamental information mismatch: the teacher may avoid obstacles before contact occurs, whereas the deployed student has no information from which to reproduce such anticipatory behavior.
More generally, actions selected using privileged information may be difficult or impossible to imitate under partial observations~\cite{chen2020learning,shenfeld2023tgrl}.
This motivates a teacher representation whose environmental knowledge is more informative than binary contact, while remaining consistent with the timing of information available to the student.

In this work, we first train a \emph{contact-gated teacher} taking a fully unexplored local obstacle map. Obstacles are added to the map only upon physical hand contact, and the detected geometry persists throughout the episode. The teacher thus maintains explicit spatial memory of prior contacts yet cannot sense obstacles before physical interaction. In training, an asymmetric critic can access the full obstacle map to offer privileged value and representation supervision.
We then distill the teacher into a recurrent \emph{contact-only student}. The student observes the relative target, proprioception, past navigation commands, and real-time left/right hand contact signals, without any obstacle or terrain map. We optimize the student to replicate the teacher's actions and latent representations. Inspired by DAgger~\cite{ross2011reduction}, control is progressively shifted from teacher to student via data aggregation, enabling the teacher to supervise states explored by the student policy. As a result, the teacher's explicit contact memory encoded in the map is embedded into the student's implicit recurrent state, yielding a final policy that requires no geometric obstacle representation.

Our contributions are summarized as follows:

\begin{itemize}
    \item We introduce a novel contact-guided blind navigation problem for humanoid robots, in which the robot reaches local navigation targets without exteroceptive sensors, using binary hand contacts as the only obstacle-specific observations.

 \item We develop a teacher--student learning framework that transfers contact-guided navigation behavior through action distillation and latent representation alignment.

    \item We propose a contact-gated teacher representation that reveals obstacles only after physical hand contacts, mitigating the temporal information mismatch between an unrestricted full-map privileged teacher and a deployable contact-only policy.

    \item We validate the proposed method in diverse simulated environments and directly deploy the policy on a real humanoid robot.
\end{itemize}

\begin{figure*}[t]
    \centering
    \vspace*{0.4cm}
    \includegraphics[width=17cm]{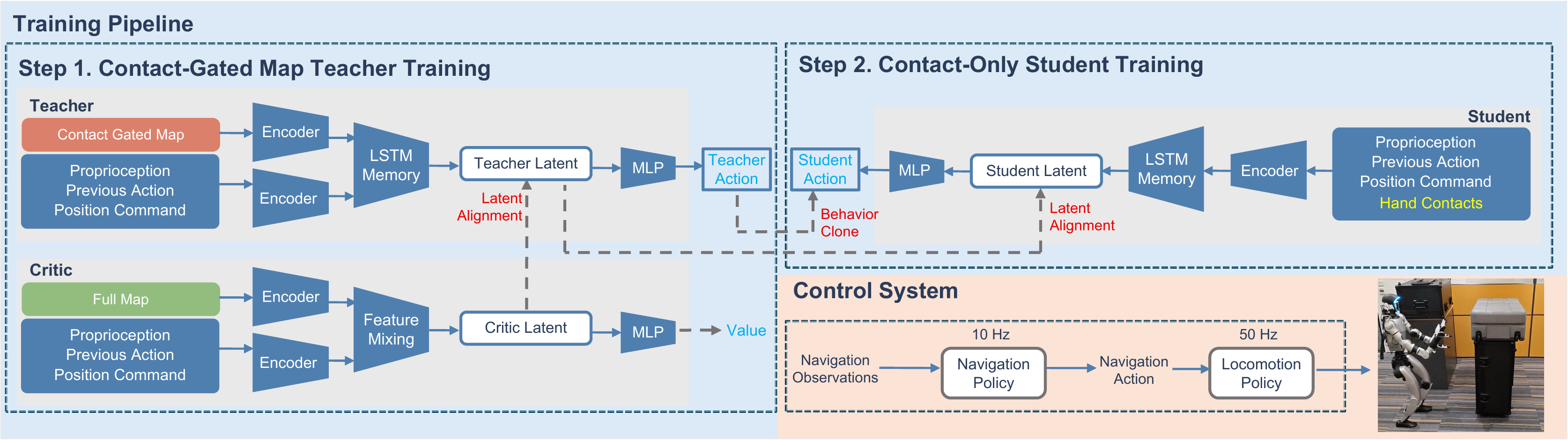}
    \caption{
       Overview of the proposed contact-guided blind-navigation framework. During simulation training, a contact-gated teacher observes obstacle geometry only after physical hand contact, while a privileged critic accesses the complete local obstacle map. The teacher is first trained with privileged supervision and then distilled into a recurrent contact-only student through action supervision and latent alignment. The final deployed system retains only the student policy and the frozen locomotion controller, and uses no camera, depth sensor, LiDAR, or obstacle map.
    }
    \label{fig:over_view}
\end{figure*}
\section{Related Work}
\label{sec:related_work}

\subsection{Learning Legged Robot Navigation}
Recent learning-based legged navigation methods achieve effective
collision avoidance by exploiting exteroceptive observations such as
depth images, LiDAR measurements, elevation maps, or 3D geometric
representations~\cite{rudin2022advanced,kim2022learningfdm,wang2025omniperception}.
These observations provide obstacle information before physical contact,
enabling proactive avoidance in cluttered and constrained
environments~\cite{he2024agile}.
Recent humanoid systems further exploit richer 3D representations to
enable whole-body traversal around ground-level, lateral, and overhead
obstacles~\cite{xue2026collision,ben2026gallant}.
Zhang et al.~\cite{zhang2024resilient} learn a recurrent local-navigation
policy that can react to obstacles missing from corrupted exteroceptive
maps by exploiting locomotion-level observations.
Unlike prior methods, our deployed policy uses no exteroceptive obstacle measurements and must discover unknown obstacles via physical hand contact.

\subsection{Contact-Aware Legged Robot Control}
Contact has been extensively exploited for robust legged and
humanoid control. Hand-environment contacts can arrest a fall
\cite{wang2018realization}, while multi-contact controllers exploit hands,
forearms, knees, or other body parts to enlarge support and maintain
balance under disturbances
\cite{samadi2020balance,rouxel2024multicontact,murooka2024whole,li2026biomimetic}.
These methods primarily address stabilization or motion execution once
an environmental contact is established, rather than using contact as
a perceptual signal for goal-directed navigation.
In contrast, we place the humanoid's hands in a protective configuration
in front of the torso and use binary hand contacts as the
obstacle-specific signal available to the deployed navigation policy.

\subsection{Privileged Learning and Policy Distillation}

Privileged learning is widely used in robot learning to exploit
information available in simulation but unavailable during deployment.
Lee et
al.~\cite{lee2020learning} distill a terrain-aware teacher into a
proprioceptive student using both action imitation and latent-feature
supervision, while Miki et al.~\cite{miki2022learning} employ a
recurrent belief encoder to infer locomotion-relevant hidden information
from noisy perception and proprioception. Similarly, RMA
\cite{kumar2021rma} learns to infer privileged environmental latents
from recent state--action history.
Policy distillation can supervise either teacher actions or internal
representations, while dataset aggregation (DAgger)
\cite{ross2011reduction} further mitigates the covariate shift between
teacher trajectories and states actually visited by the student. Unlike conventional full-state teachers, our contact-gated teacher reveals obstacle geometry only after physical contact, reducing the temporal mismatch in obstacle information between the teacher and the contact-only student. This creates a progressive information hierarchy from full-map critic to contact-gated teacher to contact-only student, enabling more observation-consistent distillation.

\section{Method}
\label{sec:method}

\subsection{Overview}
\label{subsec:overview}

We consider local goal-directed navigation for a humanoid robot without remote exteroceptive sensing. At each time step $t$, the robot is provided with a planar local navigation target
$
    \mathbf{g}_t
    =
    \left[
        \Delta x_t^B,
        \Delta y_t^B
    \right],
$
where $\Delta x_t^B$ and $\Delta y_t^B$ denote target displacement expressed in the robot's current body frame.
The robot is required to reach a commanded local target within a finite time horizon while avoiding unsafe body collisions and maintaining locomotion stability.

We adopt a hierarchical control framework consisting of a high-level navigation policy and a low-level locomotion controller, as shown in Fig. \ref{fig:over_view}.
The high-level policy outputs a planar velocity command
$
    \mathbf{a}^{\mathrm{nav}}_t
    =
    \left[
        v^{\mathrm{cmd}}_{x,t},
        v^{\mathrm{cmd}}_{y,t},
        \omega^{\mathrm{cmd}}_{z,t}
    \right],
$
where $v^{\mathrm{cmd}}_{x,t}$ and $v^{\mathrm{cmd}}_{y,t}$ are the desired body-frame linear velocities and $\omega^{\mathrm{cmd}}_{z,t}$ is the desired yaw rate.
The command is tracked by a pretrained locomotion controller~\cite{Amazon_FAR_and_Abbeel_Holosoma},
$
    \mathbf{a}^{\mathrm{joint}}_t
    =
    \pi_{\mathrm{loco}}
    \left(
        \mathbf{o}^{\mathrm{loco}}_t,
        \mathbf{a}^{\mathrm{nav}}_t
    \right),
$
where $\mathbf{o}^{\mathrm{loco}}_t$ is the locomotion observation, and $\mathbf{a}^{\mathrm{joint}}_t$ denotes the joint-level action executed by the humanoid robot.
Unlike conventional locomotion configurations, the nominal upper-body posture places both hands in front of the torso so that they can physically detect obstacles before unsafe body links make contact.

The high-level navigation policy is learned through a teacher--student framework.
We first train a contact-gated teacher that explicitly maintains a local obstacle map progressively revealed through hand contact.
We then distill the teacher into a recurrent contact-only student that receives no obstacle map and instead observes only proprioceptive states and instantaneous binary hand contacts.
After teacher-guided distillation, the student is further optimized through reinforcement learning and is the only high-level navigation policy retained for deployment.

\subsection{Contact-Gated Teacher Policy}
\label{subsec:teacher}

\begin{figure}[t]
    \centering
    \includegraphics[width=8cm]{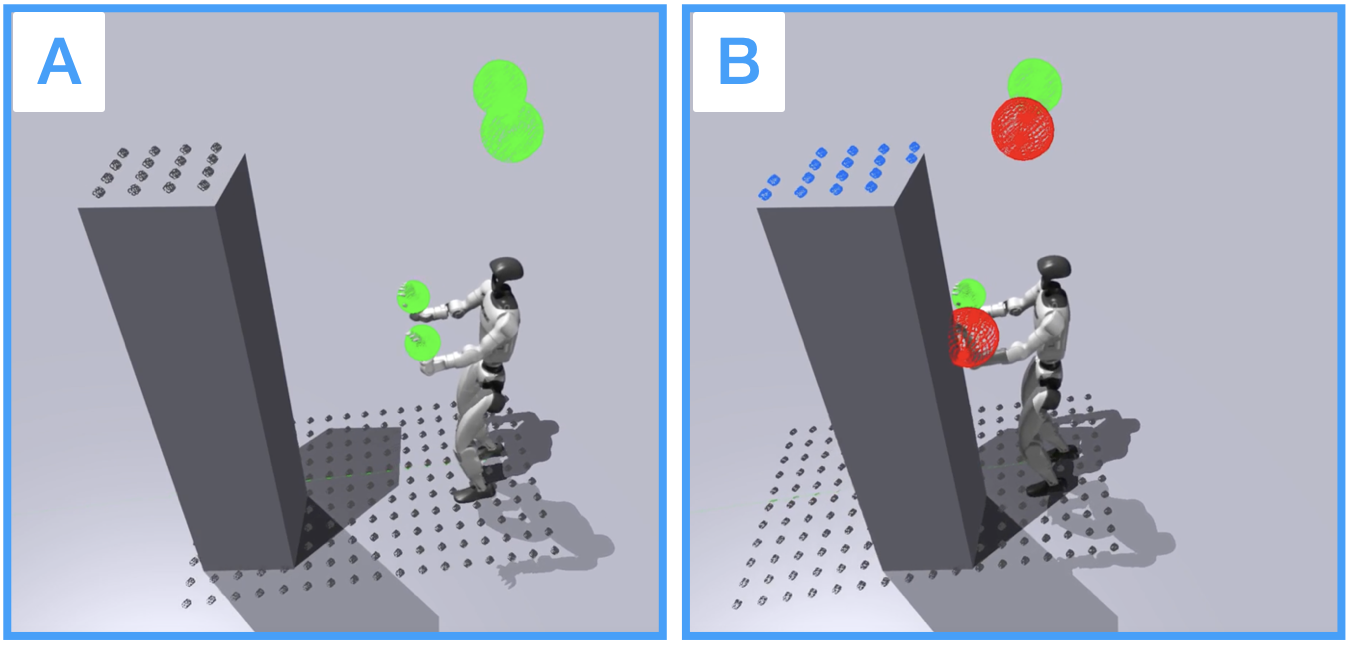}
    \caption{
       Illustration of the contact-gated obstacle map. Before physical contact (left), all obstacle information remains unrevealed and the map is initialized as gray. Once the robot contacts an obstacle with either hand (right), the occupied region is revealed as blue, while uncontacted obstacles remain unrevealed.
    }
    \label{fig:contact_gated_map}
\end{figure}

The teacher provides an intermediate representation between complete geometric perception and sparse binary contact sensing.
Instead of directly observing all surrounding obstacles, it maintains a contact-gated map that reveals an obstacle only after physical hand contact. The proposed  contact-gated map is illustrated in Fig. \ref{fig:contact_gated_map}.
\subsubsection{Contact-Gated Obstacle Map}

Let
\begin{equation*}
    \mathbf{M}^{\mathrm{full}}_t
    \in
    \{0,1\}^{H\times W}
\end{equation*}
denote a robot-centric binary obstacle map constructed from simulator geometry, where $0$ denotes collision-free space and $1$ denotes occupied space.

The teacher does not directly observe $\mathbf{M}^{\mathrm{full}}_t$.
Instead, it receives a contact-gated map
\begin{equation*}
    \mathbf{M}^{\mathrm{cg}}_t
    \in
    \{0,1\}^{H\times W},
    \qquad
    \mathbf{M}^{\mathrm{cg}}_0=\mathbf{0}.
\end{equation*}

Let $O_k$ denote the $k$-th obstacle component in simulation and let
$\chi_{k,t}\in\{0,1\}$ indicate whether it has been contacted by either hand before or at time $t$:
\begin{equation*}
    \chi_{k,t}
    =
    \max
    \left \{
        \chi_{k,t-1},
        c^{\mathrm{hand}}_{k,t}
    \right \},
\end{equation*}
where $c^{\mathrm{hand}}_{k,t}=1$ if either hand contacts $O_k$ at time $t$.
The contact-gated map is updated as
\begin{equation*}
    \mathbf{M}^{\mathrm{cg}}_t
    =
    \bigvee_{k}
    \chi_{k,t}
    \mathbf{M}^{(k)}_t,
\end{equation*}
where $\mathbf{M}^{(k)}_t$ denotes the robot-centric occupancy mask associated with $O_k$ and $\vee$ denotes element-wise logical OR.

Once an obstacle has been revealed, it remains represented for the rest of the episode.
The contact-gated map therefore provides the teacher with an explicit spatial memory of previously contacted obstacles.
A zero-valued cell in the contact-gated map represents unrevealed space rather than necessarily obstacle-free space. Constructing the complete mask of a contacted obstacle requires simulation-level knowledge of its geometry. Thus, the contact gate reduces the temporal information mismatch but does not eliminate the geometric information mismatch after contact.
The contact-gated map $\mathbf{M}^{\mathrm{cg}}_t$ is therefore used only for teacher training and is not required by the student policy.

\subsubsection{Teacher Observation and Policy}

We define the robot state as
\begin{equation*}
    \mathbf{s}_t
    =
    \left[
        \mathbf{g}_t,
        \mathbf{g}^{B,\mathrm{proj}}_t,
        \mathbf{q}_t-\mathbf{q}^{0},
        \mathbf{a}^{\mathrm{nav}}_{t-1}
    \right],
\end{equation*}
where $\mathbf{g}^{B,\mathrm{proj}}_t$ is the gravity direction expressed in the body frame, $\mathbf{q}_t-\mathbf{q}^{0}$ denotes the joint positions relative to the nominal configuration and
$\mathbf{a}^{\mathrm{nav}}_{t-1}$ is the previous navigation command. We define the teacher observation as
\begin{equation*}
    \mathbf{o}^{T}_t
    =
    \left[
        \mathbf{s}_t,
        \operatorname{vec}
        \left(
            \mathbf{M}^{\mathrm{cg}}_t
        \right)
    \right].
\end{equation*}

As shown in Fig. \ref{fig:over_view}, the teacher policy separately encodes the contact-gated map and the remaining task and robot states.
A recurrent module integrates these features over time and produces a latent representation, $\mathbf{z}^{T}_t$.
Then, the teacher policy  predicts the teacher navigation action
$\mathbf{a}^{T}_t$ with $\mathbf{z}^{T}_t$:
\begin{equation*}
    \mathbf{a}^{T}_t
    \sim
    \pi_T
    \left(
        \cdot
        \mid
        \mathbf{z}^{T}_t
    \right).
\end{equation*}

\subsection{Privileged Teacher Training}
\label{subsec:teacher_training}

The teacher is trained using FastSAC~\cite{seo2025learning}.
We use an asymmetric critic whose observation replaces the contact-gated map with the complete obstacle map:
\begin{equation*}
    \mathbf{o}^{C}_t
    =
    \left[
        \mathbf{s}_t,
        \operatorname{vec}
        \left(
            \mathbf{M}^{\mathrm{full}}_t
        \right)
    \right].
\end{equation*}
The critic therefore observes all obstacles inside the local map independently of whether they have been contacted, while the teacher actor observes only contact-revealed geometry.
In addition to the standard FastSAC objective, the teacher representation is regularized using the privileged critic representation:
\begin{equation*}
    \mathcal{L}^{T}_{\mathrm{lat}}
    =
    \left\|
        \mathbf{z}^{T}_t
        -
        \operatorname{sg}
        \left(
            \mathbf{z}^{C}_t
        \right)
    \right\|_2^2,
\end{equation*}
where $\mathbf{z}^{C}_t$ denotes the privileged critic representation, and
 $\operatorname{sg}(\cdot)$ denotes stop-gradient.
This objective allows complete geometric information to guide teacher representation learning without directly exposing the complete map to the teacher.

\subsection{Contact-Only Student Policy}
\label{subsec:student}

Although the contact-gated teacher learns effective navigation behavior, its obstacle representation relies on simulation-level geometric information.
We therefore train a student policy that completely removes both the contact-gated map and the complete obstacle map. We define the student observation as
\begin{equation*}
    \mathbf{o}^{S}_t
    =
    \left[
        \mathbf{s}_t,
        c^L_t,
        c^R_t
    \right],
\end{equation*}
where $c^L_t,c^R_t\in\{0,1\}$ denote the instantaneous binary contact states of the left and right hands.

The student does not observe terrain height, obstacle geometry, obstacle identity, or any form of obstacle map.
A recurrent encoder integrates the robot states and binary contact observations over time, and produces a latent representation, $ \mathbf{z}^{S}_t$.
The student policy generates the student action:
\begin{equation*}
    \mathbf{a}^{S}_t
    \sim
    \pi_S
    \left(
        \cdot
        \mid
        \mathbf{z}^{S}_t
    \right).
\end{equation*}

The contact-gated teacher explicitly records previously contacted obstacles in a spatial map.
In contrast, the student must infer contact events, retain their navigation relevance in its recurrent state, and determine when the corresponding avoidance behavior should terminate.

\subsection{Student Policy Learning}
\label{subsec:teacher_student}

The student is trained in two stages: teacher-guided policy distillation, followed by student-only reinforcement learning.

\subsubsection{Teacher-Guided Distillation}

After teacher training has converged, all teacher parameters are frozen.
During student data collection, the teacher and student are evaluated at the same environment state using their respective observations. Control is gradually transferred from the teacher to the student using a teacher-execution probability $\beta_k$, where $k$ denotes the student-training iteration:
\begin{equation*}
    \beta_k
    =
    \max
    \left \{
        0,
        1-\frac{k}{K_D}
    \right \},
\end{equation*}
where $K_D$ denotes the duration of the distillation stage.
The navigation command executed in the environment is sampled according to
\begin{equation*}
    \mathbf{a}^{\mathrm{exec}}_t
    =
    \begin{cases}
        \mathbf{a}^{T}_t,
        & \text{with probability } \beta_k,\\
        \mathbf{a}^{S}_t,
        & \text{otherwise}.
    \end{cases}
\end{equation*}

At the beginning of training, data collection is dominated by the converged teacher.
As $\beta_k$ decreases, the student increasingly visits states induced by its own behavior, while the teacher continues to provide supervision at those states.
This DAgger-style control transition reduces the distribution shift between teacher demonstrations and student rollouts.

The distillation objective consists of two complementary terms.
First, a behavior-cloning loss encourages the mean action predicted by the student policy to match that of the teacher.
Second, a representation-alignment loss encourages the student's latent representation to approximate the corresponding teacher representation.
The two losses are jointly optimized, with a weighting coefficient controlling the contribution of representation alignment.
Gradients are applied only to the student, while the converged teacher remains frozen throughout distillation.
Since both policies are recurrent, training samples are drawn as continuous trajectory segments rather than independent transitions, preserving the temporal context required by their recurrent states.

\subsubsection{Student Reinforcement Learning}

After the distillation stage, the teacher is removed from both data collection and policy optimization.
The student then interacts with the environment using only its own observations and is further optimized with FastSAC~\cite{Amazon_FAR_and_Abbeel_Holosoma}.
An asymmetric full-map critic may still be used to improve training efficiency, while the teacher actor and contact-gated map are no longer involved.
This stage allows the student to deviate from teacher behavior and adapt its policy to the information available during deployment.

\subsection{Navigation Reward}
\label{subsec:navigation_reward}

The teacher and student jointly optimize a unified navigation reward function, which consists of two reward components as well as navigation penalty terms.

\subsubsection{Task Reward}

Following~\cite{rudin2022advanced}, the task reward is activated during the final portion of the episode:
\begin{equation*}
    r_t^{\mathrm{task}}
    =
    \begin{cases}
        \displaystyle
        \frac{1}{T_r}
        \frac{1}{
            1+
            \left\|
                \mathbf{x}_{b,t}
                -
                \mathbf{x}^{*}_{b}
            \right\|_2^2
        },
        &
        t>T-T_r,\\[3mm]
        0,
        &
        \mathrm{otherwise},
    \end{cases}
\end{equation*}
where $T$ is the total episode horizon, $T_r$ denotes the duration of the terminal reward window, $\mathbf{x}_{b,t}$ and $\mathbf{x}^{*}_{b}$ denote the current and desired base positions, respectively.
This reward encourages the robot to reach the target sufficiently early and remain close to it during the final portion of the episode.

\subsubsection{Exploration Reward}

To provide dense directional guidance, we reward base motion aligned with the target direction:
\begin{equation*}
    r_t^{\mathrm{exp}}
    =
    \frac{
        \dot{\mathbf{x}}_{b,t}^{\top} \cdot
        \left(
            \mathbf{x}^{*}_{b}
            -
            \mathbf{x}_{b,t}
        \right)
    }{
        \left\|
            \dot{\mathbf{x}}_{b,t}
        \right\|_2
        \left\|
            \mathbf{x}^{*}_{b}
            -
            \mathbf{x}_{b,t}
        \right\|_2
        +
        \epsilon
    },
\end{equation*}
where $\epsilon>0$ prevents numerical singularities.
This term encourages progress toward the target without prescribing a specific obstacle-avoidance strategy.

\subsubsection{Navigation Penalties}

We include three lightweight penalties to regularize the learned navigation behavior: 1) a heading--motion alignment penalty that encourages the robot yaw direction to remain consistent with its planar motion direction, reducing sustained sideways or backward locomotion; 2) a collision penalty that penalizes obstacle contacts involving body links other than the two hands, while allowing the hands to serve as valid physical probes; and 3) a near-goal stopping penalty that suppresses excessive base velocity near the commanded target to promote stable arrival.

\section{Simulation Experiments}

\subsection{Environments}
\label{subsec:sim_settings}

We conduct all simulation experiments in Isaac Gym~\cite{makoviychuk2021isaacgym} using the same humanoid model and frozen low-level locomotion controller described in Sec.~\ref{sec:method}.
Each high-level navigation method outputs the desired planar velocity command
$[v_x^{\mathrm{cmd}},v_y^{\mathrm{cmd}},\omega_z^{\mathrm{cmd}}]$, which is executed by the shared locomotion controller.
Unless otherwise specified, all learning-based methods use the same navigation reward, action limits, training environments, and total interaction budget.
For evaluation, each method is tested on the same set of randomly generated scene instances using multiple training seeds.
The policy mean is used for evaluation without exploration noise.

\subsection{Test Scenarios}
We construct three evaluation scenarios:
\begin{itemize}
    \item \textbf{Frontal Obstacle:}
    A single obstacle is placed directly between the initial robot position and the navigation target.
    The robot must detect the obstacle through hand contact, bypass it, and recover target-directed motion.

    \item \textbf{Laterally Offset Obstacle:}
    The obstacle is randomly shifted to the left or right of the direct start--goal path.
    This scenario evaluates whether the policy selects an avoidance direction according to the contacted hand and local geometry, rather than always following a fixed bypass direction.

    \item \textbf{Staggered Obstacles:}
    Two obstacles are placed sequentially with opposite lateral offsets.
    The robot must handle multiple contact events, adapt its avoidance maneuvers, and repeatedly recover motion toward the target.

\end{itemize}
For each test scenario, obstacle sizes, poses, target positions, and initial robot states are randomly sampled from predefined bounded ranges. Evaluation instances are generated independently of training trajectories, and all compared methods are evaluated on an identical set of 500 test instances.

\subsection{Evaluation metrics}
We report the following primary metrics:

\begin{itemize}
    \item \textbf{Success Rate (SR):}
    the percentage of episodes in which the robot reaches the target within the prescribed time horizon without falling;

    \item \textbf{Average Unsafe Body Collisions (UC):}
    the average number of obstacle contacts involving body links other than the two hands;

    \item \textbf{Average Time Cost  (TC):}
    the average time required to reach the target, computed over only successful episodes.
\end{itemize}
Note that a successful episode may still involve unsafe body contacts, which are evaluated separately using the UC metric.

\subsection{Comparison and Ablation Methods}
\label{subsec:comparison_methods}

We compare our recurrent contact-only student with two representative learning-based legged navigation baselines \cite{rudin2022advanced,zhang2024resilient}. For fair comparison, both are adapted to our humanoid hierarchical-control framework with the same action space, locomotion controller, and navigation reward.

\begin{itemize}
\item \textbf{Oracle Perception:}
Adapted from \cite{rudin2022advanced}, the policy observes a complete robot-centric obstacle map, the relative target, and proprioceptive states, but no hand-contact information. During evaluation, the initial obstacle map is frozen throughout the episode, modeling navigation under complete perceptual failure.

\item \textbf{Proprioception-Only RL:}
Following \cite{zhang2024resilient}, the recurrent policy observes the relative target, joint positions, and previous navigation command, but no hand-contact states. It is trained from scratch and must infer obstacle interactions solely from the proprioceptive measurements.
\end{itemize}

We also evaluate different settings for ablation studies:
\begin{itemize}

    \item \textbf{Student RL from Scratch:}    The student uses the same observation space, recurrent architecture, reward, and FastSAC training procedure as the proposed method, but is initialized randomly and trained without teacher action supervision or latent distillation.

    \item \textbf{No Contact:}
    A separate student policy is trained without the two binary hand-contact observations.
    All other observations, network components, rewards, and training settings remain unchanged.

    \item \textbf{No Memory:}
    The recurrent student encoder is replaced by a feed-forward policy with a comparable parameter count.
    The policy still observes the current binary hand contacts but cannot retain information after contact disappears.

\end{itemize}

\subsection{Emergent Contact-Guided Behaviors in Simulation}
\label{subsec:emergent_behaviors}

\begin{figure}[htbp]
    \centering
    \vspace*{0.4cm}
    \includegraphics[width=7cm]{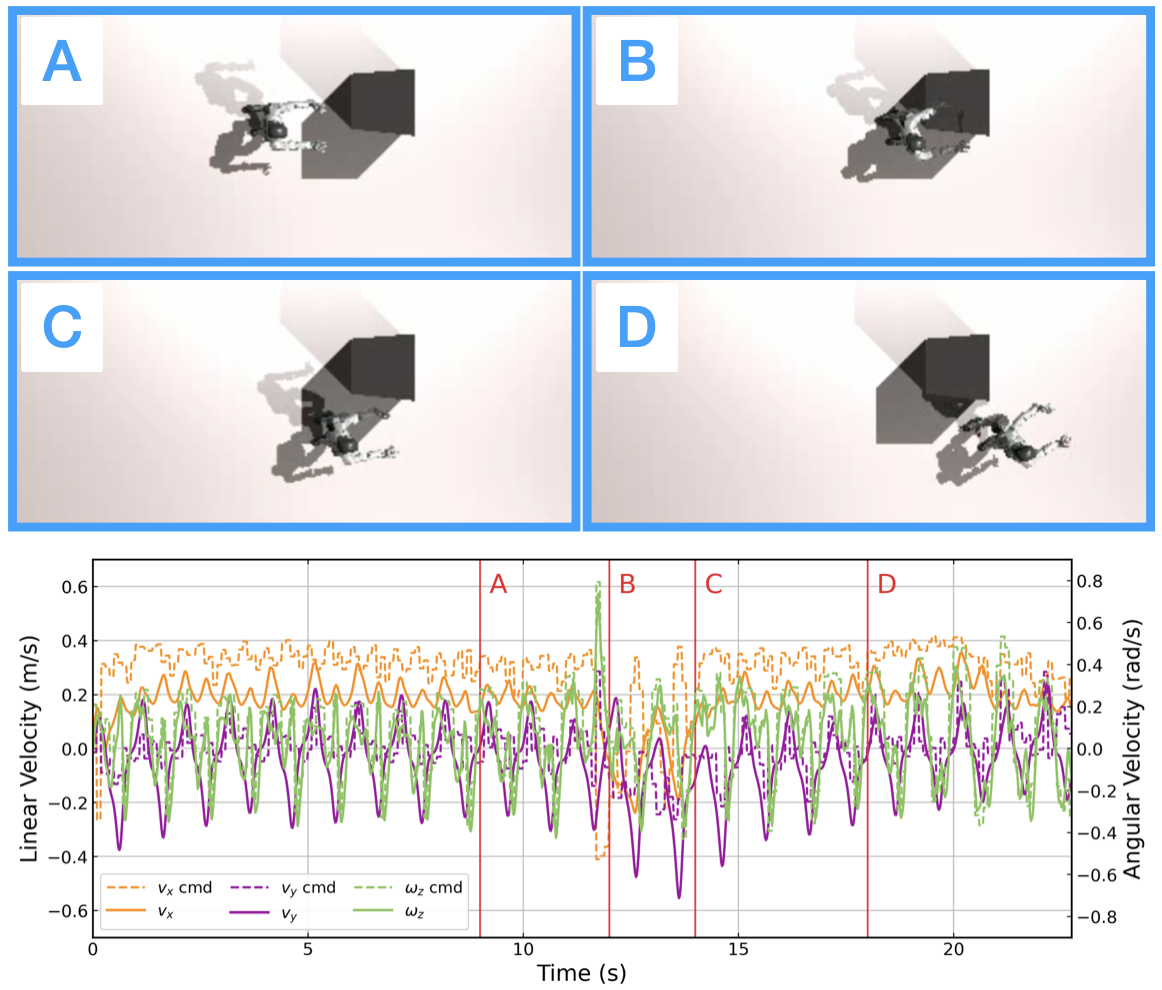}
    \caption{
        Emergent contact-guided navigation in the frontal-obstacle scenario.
        The robot initially moves directly toward the target, detects the previously unseen obstacle through hand contact, executes a lateral avoidance maneuver, and subsequently recovers target-directed motion after clearing the obstacle.
    }
    \label{fig:frontal_behavior}
\end{figure}

\begin{figure}[htbp]
    \centering
    \includegraphics[width=7cm]{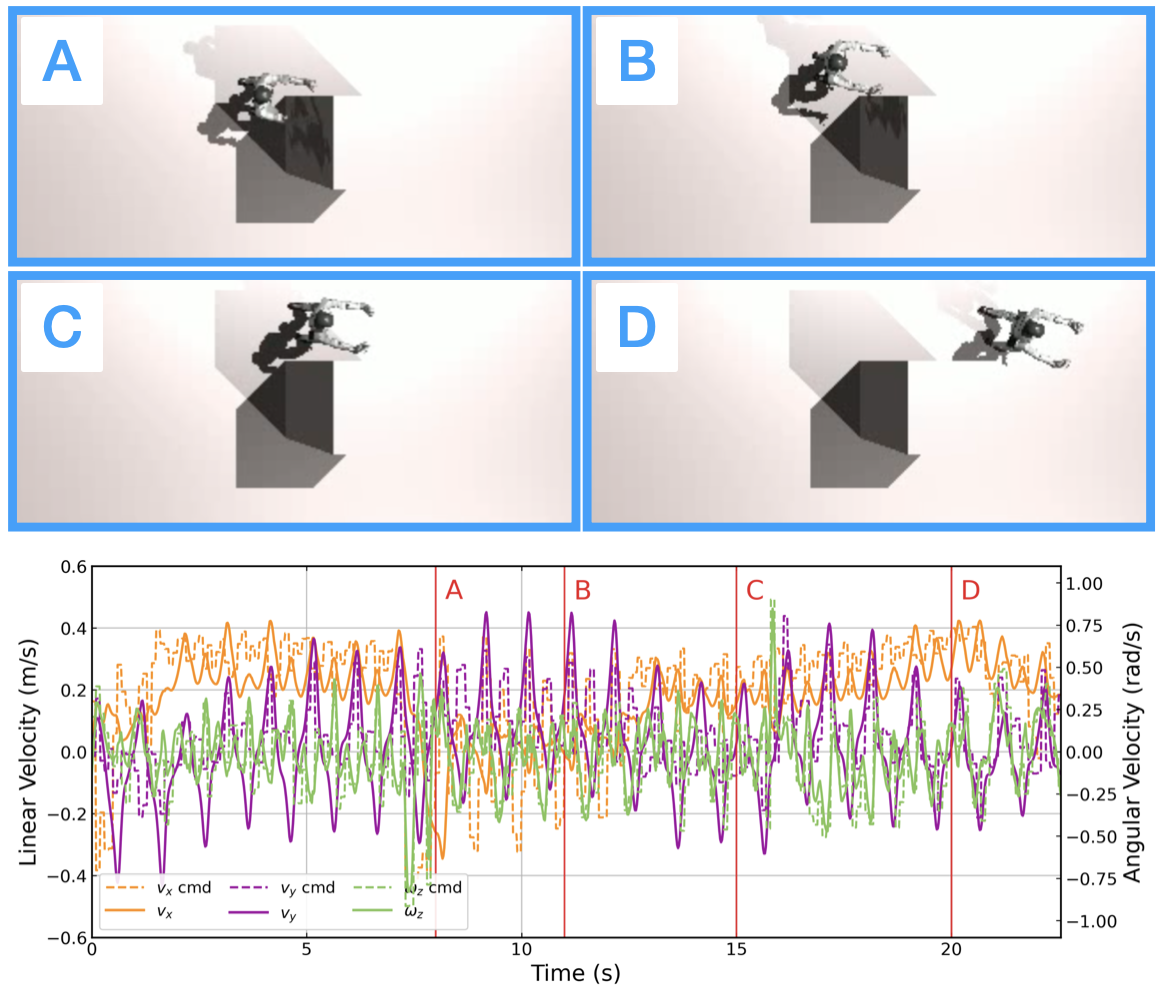}
    \caption{
        Emergent contact-guided navigation in the laterally offset obstacle scenario.
        A unilateral hand contact causes the student policy to steer away from the contacted side, bypass the obstacle, and resume progress toward the navigation target.
    }
    \label{fig:offset_behavior}
\end{figure}

\begin{figure}[htbp]
    \centering
    \vspace*{0.4cm}
    \includegraphics[width=7cm]{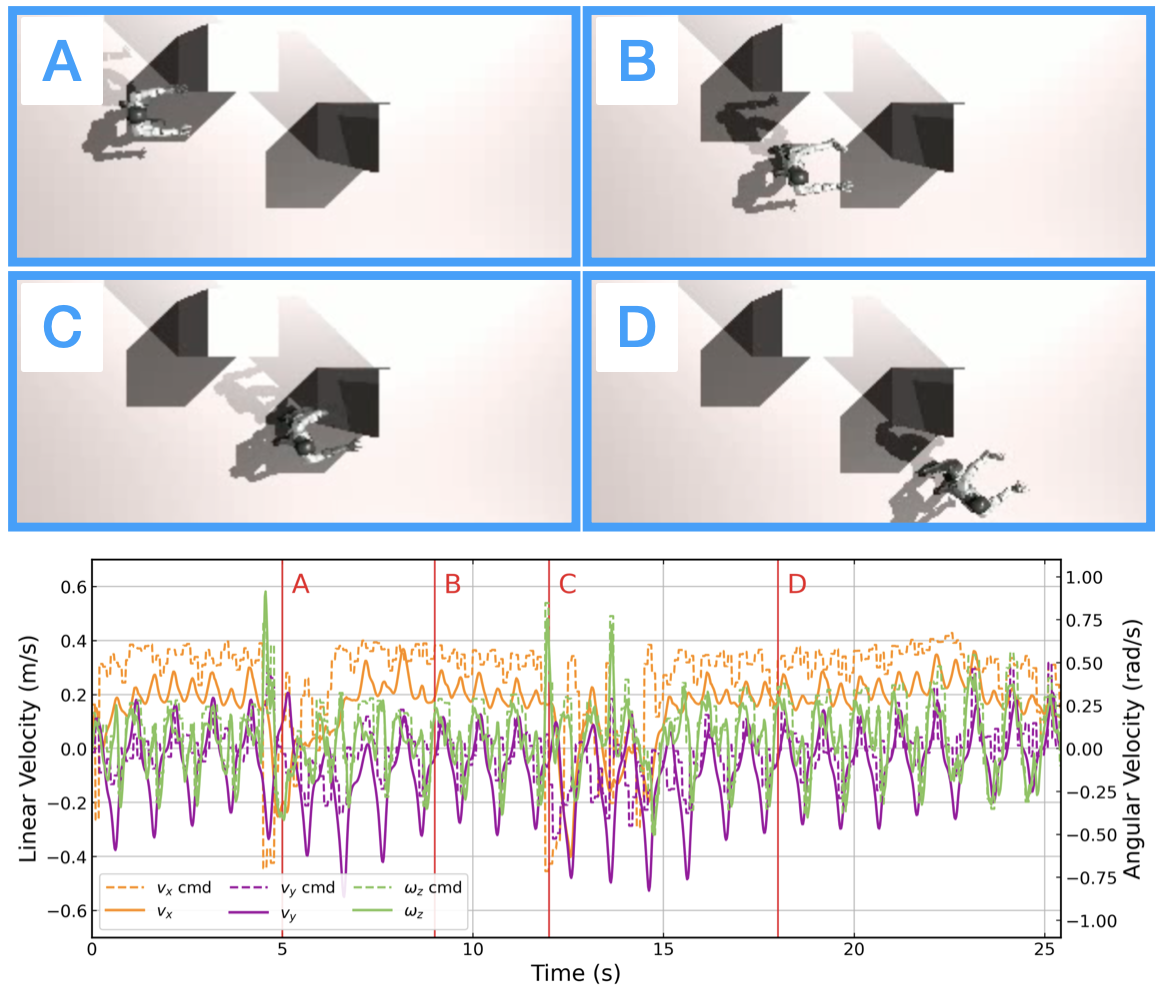}
    \caption{
        Emergent contact-guided navigation in the staggered-obstacle scenario.
        The robot responds to successive contact events, updates its avoidance commands, and navigates past both obstacles before reaching the target.
    }
    \label{fig:staggered_behavior}
\end{figure}
Figures~\ref{fig:frontal_behavior}--\ref{fig:staggered_behavior} show representative trajectories of the learned student policy in three simulation scenarios. Without access to obstacle geometry, the robot initially moves toward the target. Upon hand contact, the policy promptly adjusts its velocity command to reduce motion into the obstacle and initiate lateral or turning avoidance. Notably, the avoidance maneuver often persists after contact is lost, indicating that the recurrent policy retains short-term interaction information. After clearing the obstacle, the robot resumes target-directed motion.

In the frontal-obstacle scenario (Fig.~\ref{fig:frontal_behavior}), the direct start--goal path is fully blocked. After contacting the obstacle, the robot reduces forward motion and generates lateral and rotational commands to bypass it, continuing the maneuver until sufficient clearance is achieved. For the offset obstacle (Fig.~\ref{fig:offset_behavior}), contact occurs predominantly on one hand, and the policy steers toward the opposite side, showing that the avoidance response depends on the contact configuration rather than a fixed bypass direction. In the staggered-obstacle scenario (Fig.~\ref{fig:staggered_behavior}), the robot successively reacts to obstacles and updates its avoidance commands accordingly, eventually clearing both obstacles and reaching the target.

These behaviors emerge without manually designed contact-triggered rules. Hand contact is provided only as a binary observation, while the navigation objective rewards target reaching and penalizes unsafe body interaction. The results suggest that teacher-guided distillation together with recurrent policy learning enables the student to convert sparse contact events into an implicit contact-conditioned navigation strategy.

\begin{figure}[htbp]
    \centering
    \includegraphics[width=8cm]{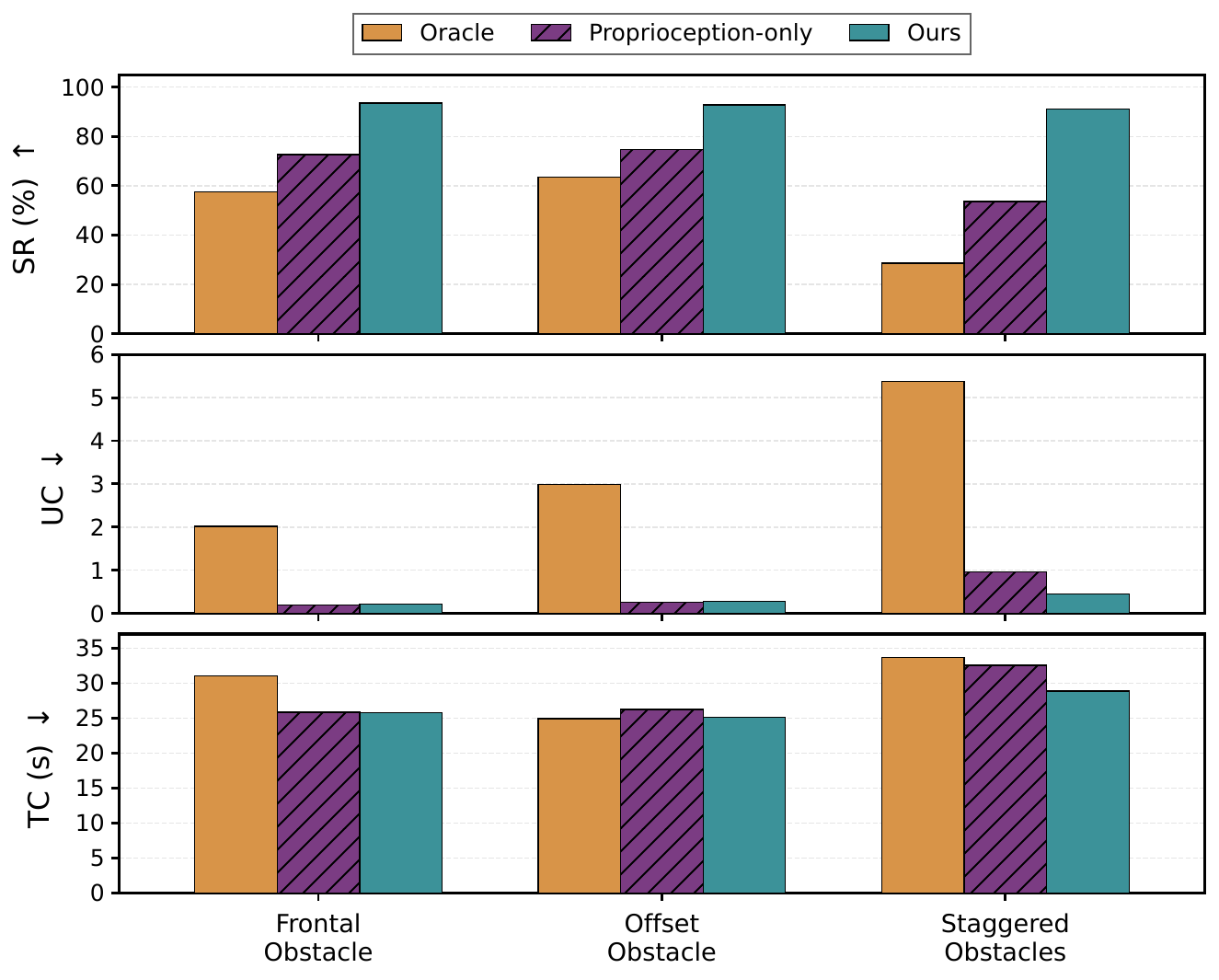}
    \caption{
        Results of comparison studies. The proposed policy achieves the highest navigation success rates and a favorable overall trade-off between interaction safety and completion efficiency.
    }
    \label{fig:comparison_results}
\end{figure}

\subsection{Comparison Results}
\label{subsec:comparison_results}

Fig. \ref{fig:comparison_results}  shows that the proposed contact-guided
policy achieves the highest navigation success rates across all test
scenarios and a favorable overall trade-off between interaction safety
and completion efficiency, indicating that explicit contact information
is particularly valuable when navigation requires multiple successive
obstacle interactions.

The Oracle Perception baseline degrades when its obstacle map is no
longer updated. Although the policy is trained with complete geometric
information, the frozen map does not provide updated geometric
observations during navigation. These results highlight the vulnerability
of navigation policies that rely on continuously updated exteroceptive
observations under the modeled perceptual failure.

Proprioception-Only RL is more robust to sensor failure because physical
collisions can indirectly perturb the joint states.
However, such proprioceptive consequences are delayed and ambiguous,
especially when several obstacles must be handled sequentially.
In contrast, binary hand contacts provide an immediate and
side-specific indication of obstacle interaction, enabling the proposed
student to achieve a better overall balance between navigation success,
interaction safety, and completion efficiency.

\subsection{Ablation Studies}
\label{subsec:ablation_studies}

Table~\ref{tab:ablation_comparison} summarizes the ablation results, from which we draw the following conclusions.

\emph{Teacher-guided learning provides an effective initialization for contact-conditioned navigation.}
Training the same recurrent student from scratch with reinforcement learning reduces the success rate in all scenarios, with the largest drop in the staggered-obstacle task.
Since the observation space, network architecture, reward, and RL algorithm are unchanged, the performance gap highlights the benefit of action and latent supervision from the contact-gated teacher.

\emph{Binary hand contacts provide direct and side-specific interaction information.}
Removing the contact signals decreases navigation success and increases unsafe body collisions, especially in the staggered-obstacle scenario.
Although joint-state changes can partially indicate collisions, they neither explicitly identify the contacting hand nor clearly distinguish contact from ordinary locomotion disturbances.
Binary contact observations therefore provide a compact and informative cue for selecting avoidance responses.

\emph{Recurrent memory helps maintain and update avoidance intentions.}
The No-Memory policy remains competitive in simpler single-obstacle scenarios but degrades substantially in the staggered-obstacle task.
This suggests that instantaneous contact may trigger an initial response, but is insufficient to determine when an obstacle has been cleared or how the avoidance direction should change after subsequent contacts.
Recurrent memory enables the policy to retain contact information after the signal disappears and update its internal state upon new interactions.

\begin{table}[t]
    \centering
    \vspace*{0.4cm}
    \caption{Ablation Results in Simulation}
    \label{tab:ablation_comparison}
    \scriptsize
    \setlength{\tabcolsep}{3.2pt}
    \renewcommand{\arraystretch}{1.12}
    \begin{tabular}{llcccc}
        \toprule
        \textbf{Metric}
        & \textbf{Scenario}
        & \textbf{RL-Scratch}
        & \textbf{No-Contact}
        & \textbf{No-Memory}
        & \textbf{Ours} \\
        \midrule

        \multirow{4}{*}{\shortstack{SR (\%)\\$\uparrow$}}
        & Frontal Obstacle
        & 78.8 & 73.8 & 79.8 & \textbf{93.6} \\
        & Offset Obstacle
        & 75.4 & 83.0 & 78.8 & \textbf{92.8} \\
        & Staggered Obstacles
        & 68.2 & 62.2 & 24.4 & \textbf{91.0} \\
        & Average
        & 74.1 & 73.0 & 61.0 & \textbf{92.5} \\

        \midrule

        \multirow{4}{*}{\shortstack{UC\\$\downarrow$}}
        & Frontal Obstacle
        & 0.280 & \textbf{0.144} & 0.354 & 0.210 \\
        & Offset Obstacle
        & \textbf{0.236} & 0.283 & 0.558 & 0.280 \\
        & Staggered Obstacles
        & 0.586 & 1.014 & 0.882 & \textbf{0.452} \\
        & Average
        & 0.367 & 0.480 & 0.598 & \textbf{0.314} \\

        \midrule

        \multirow{4}{*}{\shortstack{TC (s)\\$\downarrow$}}
        & Frontal Obstacle
        & \textbf{24.048} & 26.714 & 29.723 & 25.794 \\
        & Offset Obstacle
        & 26.587 & \textbf{24.455} & 30.121 & 25.124 \\
        & Staggered Obstacles
        & 31.573 & 29.314 & 30.900 & \textbf{28.881} \\
        & Average
        & 27.403 & 26.828 & 30.248 & \textbf{26.600} \\

        \bottomrule
    \end{tabular}
\end{table}

\section{Real Robot Experiments}
\label{subsec:real_robot}
\begin{figure*}[t]
    \centering
    \vspace*{0.4cm}
    \includegraphics[width=17cm]{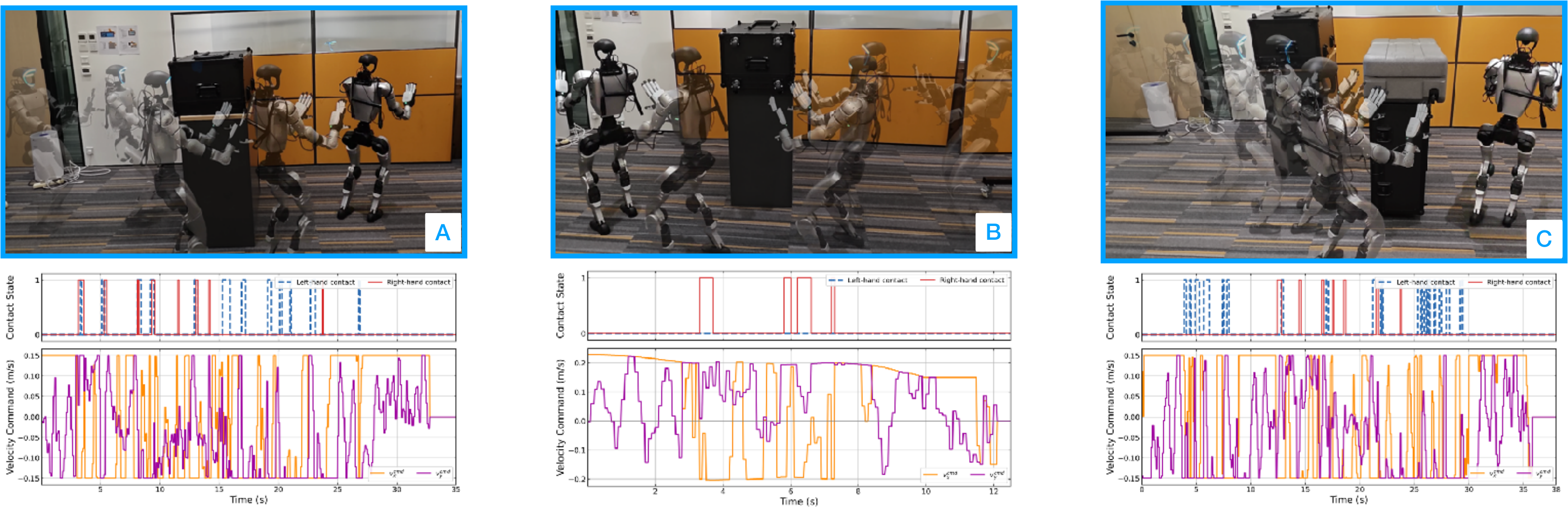}
    \caption{
       Real-world contact-guided navigation on the Unitree G1 humanoid robot.
Top: temporal composites illustrating the robot motion in
(A) frontal-obstacle, (B) offset-obstacle, and (C) staggered-obstacle scenarios.
The robot discovers previously unseen obstacles through physical hand contact,
adjusts its motion to bypass them, and subsequently recovers target-directed locomotion.
Bottom: synchronized binary left/right hand-contact states and the corresponding planar velocity commands.
The changes in velocity commands following contact events demonstrate the contact-conditioned navigation behavior of the deployed student policy.
    }
    \label{fig:real_robot}
\end{figure*}

We further deploy the learned student policy directly on a Unitree G1 humanoid robot and reproduce the three simulation scenarios in the real world, including the frontal-obstacle, offset-obstacle, and staggered-obstacle settings, as illustrated in Fig.~\ref{fig:real_robot}. The Unitree G1 is equipped with two Inspire tactile dexterous hands, whose tactile measurements are thresholded to detect physical interaction and generate the binary left- and right-hand contact states used by the student policy.
 The high-level policy outputs planar velocity commands, which are executed by the frozen low-level locomotion controller. The real-world obstacle layouts are arranged to match the corresponding simulation settings, allowing us to directly evaluate whether the learned contact-guided navigation behaviors transfer to the physical robot.

As shown in Fig.~\ref{fig:real_robot}, the robot reaches the target in the representative trials for all three scenarios by adapting its navigation commands according to physical contact. The synchronized contact and velocity-command profiles further show that hand-contact events are accompanied by clear changes in the commanded planar motion, enabling the robot to avoid the encountered obstacle and subsequently recover target-directed locomotion. In the staggered-obstacle scenario, the policy responds to multiple successive contacts and continuously adjusts its motion direction, demonstrating that the recurrent student can preserve and update contact-related information during real-world navigation. These results confirm that the proposed contact-only student can be directly deployed on a humanoid robot and retain the contact-guided avoidance behaviors learned in simulation.

\section{Conclusion}

This paper presented a contact-guided blind navigation framework for humanoid robots without remote obstacle sensing.
The proposed hierarchical teacher--student method transfers navigation behaviors from a contact-gated teacher with privileged geometric supervision to a recurrent student that receives only proprioception, relative-goal information, and two binary hand-contact signals.
Simulation results demonstrated that the proposed policy achieves higher navigation success and a favorable overall trade-off between interaction safety and completion efficiency.
The ablation studies further confirmed the complementary roles of teacher-guided learning, explicit hand-contact observations, and recurrent memory.
Real-world experiments showed that the learned policy can use physical hand contact to trigger avoidance maneuvers and recover motion toward the target.

Contact-only navigation is inherently local and reactive, providing limited information for long-horizon planning.
The fixed protective hand configuration also limits the range of detectable obstacle geometries. Active hand exploration could further improve obstacle discovery and navigation in environments with complex three-dimensional structures.
A promising direction is to combine contact sensing with remote exteroception for multimodal navigation.
Remote perception can support global planning, while contact feedback serves as a robust fallback under perceptual degradation.

\bibliographystyle{IEEEtran}
\bibliography{ref}
\end{document}